\documentclass[10pt,twocolumn,letterpaper]{article}

\usepackage[OT1]{fontenc}
\usepackage[pagenumbers]{cvpr} %

\definecolor{bestblue}{RGB}{0,102,204}
\definecolor{secondorange}{RGB}{230,120,0}
\newcommand{\best}[1]{{\color{bestblue}\bfseries\boldmath #1}}
\newcommand{\second}[1]{{\color{secondorange}#1}}

\usepackage{amssymb}
\usepackage{capt-of}
\usepackage{multirow}

\definecolor{cvprblue}{rgb}{0.21,0.49,0.74}
\usepackage[pagebackref,breaklinks,colorlinks,allcolors=cvprblue]{hyperref}

\def\confName{CVPR}
\def\confYear{2027}

\title{Dash3R: Learning and Evaluating In-the-wild Dashcam Odometry}

\author{%
{\normalsize Pujith Kachana\textsuperscript{1}\enspace
Samuel Li\textsuperscript{1}\enspace
Juan Jose Tarrio\textsuperscript{1}\enspace
Zhengqing Wang\textsuperscript{1,2}\enspace
Flavian Pegado\textsuperscript{1}\enspace
Jiezhi Yang\textsuperscript{1}}\\
{\normalsize Thomas Kollar\textsuperscript{1}\enspace
Prajwal Chidananda\textsuperscript{1}\enspace
Saurabh Nair\textsuperscript{1}\enspace
Yasutaka Furukawa\textsuperscript{1,2}\enspace
Matthew Brown\textsuperscript{1}}\\[3pt]
{\normalsize \textsuperscript{1}Wayve\qquad
\textsuperscript{2}Simon Fraser University}\\
{\normalsize\href{https://dash3r-vo.github.io/}{\texttt{https://dash3r-vo.github.io/}}}%
}

\begin{document}
\twocolumn[{%
\renewcommand\twocolumn[1][]{#1}%
\maketitle
\begin{center}
    \centering
    \includegraphics[width=\textwidth]{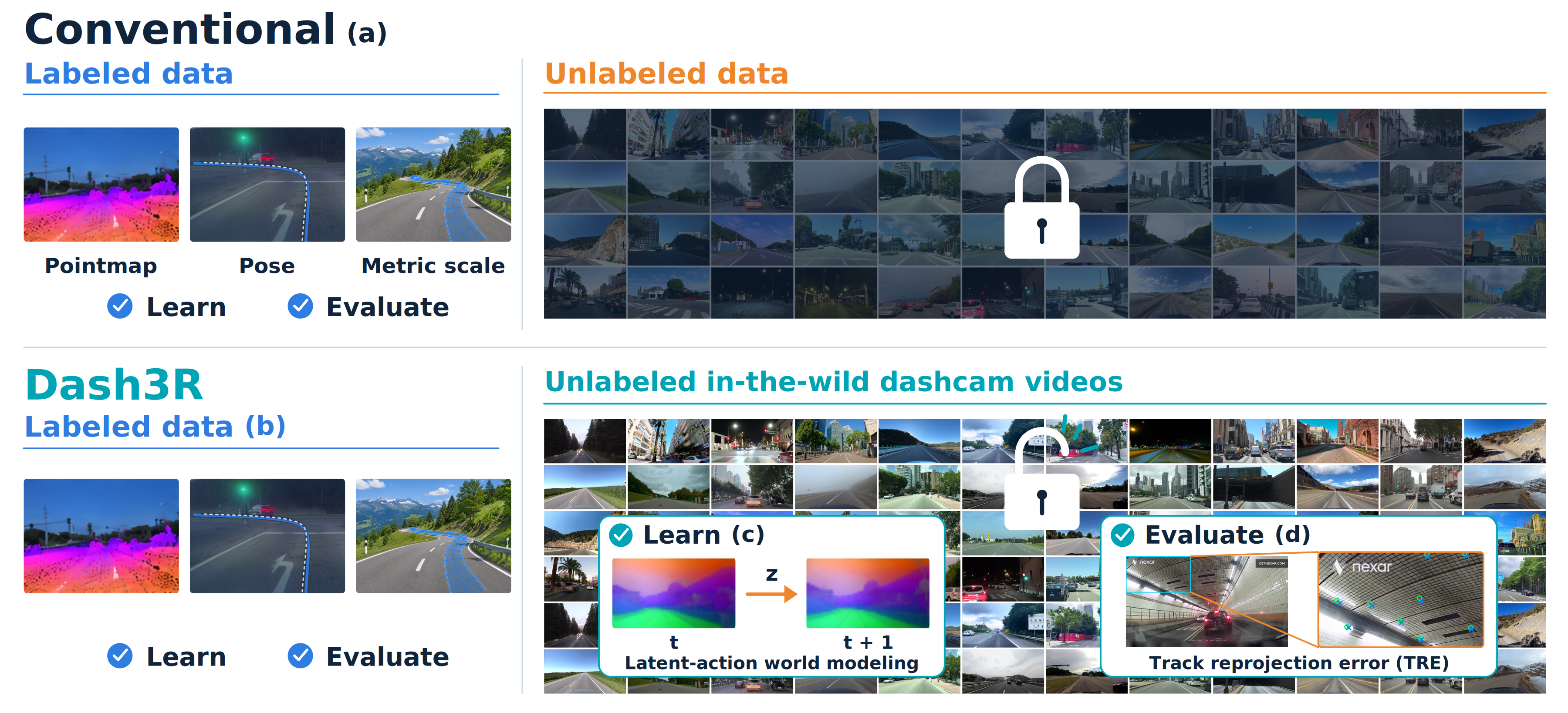}
    \captionof{figure}{\textbf{Dash3R unlocks unlabeled dashcam video for learning and evaluation.} \textbf{(a)} Conventional labeled-only workflows learn and evaluate on annotated data, leaving unlabeled video unused. \textbf{(b)} Dash3R retains labeled learning and evaluation for geometry, pose, and metric scale. \textbf{(c)} Latent-action world modeling incorporates unlabeled video by predicting DINOv3 features at \(t+1\) from features at \(t\), conditioned on a pose-derived latent action \(z\). \textbf{(d)} Dash3R-Bench evaluates held-out unlabeled video using track reprojection error (TRE), a geometric-consistency proxy comparing observed static-point tracks with their reprojections under predicted poses, without ground-truth trajectories.}
    \label{fig:overview}
\end{center}
\vspace{2mm}
}]

\begin{abstract}
We present \textbf{Dash3R} and \textbf{Dash3R-Bench}, a training and evaluation recipe and benchmark to extend visual odometry to in-the-wild dashcam video, where neither training labels nor evaluation ground truth exist.
The \textbf{Dash3R model} is a feed-forward metric visual odometry model trained jointly on pose-labeled driving data and 24M unlabeled dashcam clips. \textbf{Dash3R} performs latent-action world modeling over DINOv3 features, so self-supervision shapes the pose representation without pose labels.
\textbf{Dash3R-Bench} is a public benchmark for ego-motion beyond instrumented capture. It pairs RTK/INS ground truth for 1{,}000 diverse, curated fleet scenes with 1{,}000 online dashcam videos, scored by the label-free \emph{Track Reprojection Error} (TRE) as a proxy metric. We release Dash3R-Bench with the clips, ground-truth trajectories, precomputed tracks, and evaluation code.
The Dash3R model is state-of-the-art on Sim(3)-aligned trajectory error on fleet driving data, and achieves the lowest TRE on in-the-wild dashcam data.
\end{abstract}

\section{Introduction}
\label{sec:intro}

\begin{figure}[t]
    \centering
    \includegraphics[width=\linewidth]{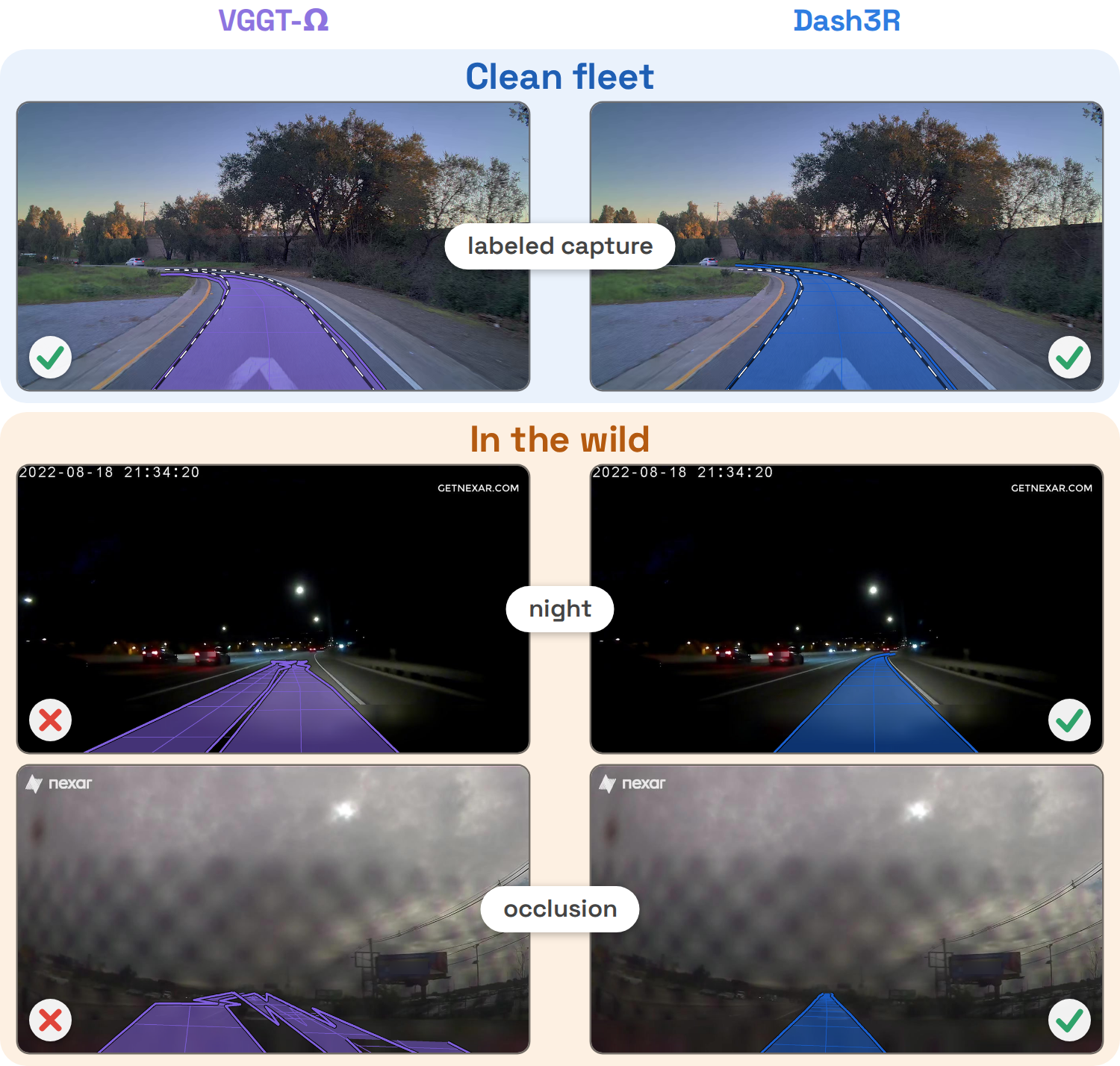}
    \caption{\textbf{The generalization gap of pose estimation models.} Predicted 4\,s ego-motion drawn on the road. Both methods match the ground truth (dashed) on clean fleet driving, but on in-the-wild dashcam video VGGT-$\Omega$~\cite{wang2026vggtomega} fails silently while the Dash3R model stays in the lane. Selected examples; VGGT-$\Omega$ is scaled to the reference path and the dashcam calibration is assumed.}
    \label{fig:blindspot}
\end{figure}

Video is becoming a predominant source of data for embodied AI. Driving logs~\cite{yu2020bdd100k,yang2024genad,zhang2022aco}, robot demonstrations~\cite{padalkar2024openx}, egocentric recordings~\cite{grauman2022ego4d,kareer2024egomimic,hoque2025egodex}, and gameplay~\cite{baker2022vpt} capture behavior at a scale and diversity that curated collection cannot match, and already drive self-supervised pretraining~\cite{assran2025vjepa2}, world models~\cite{hu2023gaia1,bruce2024genie}, and policy learning~\cite{zhang2022aco,schmidt2024lapo}. In driving, camera ego-motion is the action of interest for policies and world models~\cite{zhang2022aco,wu2023ppgeo,hu2023gaia1,yang2024genad}, and feed-forward geometry models~\cite{wang2024dust3r,wang2025vggt,lin2025da3} now recover it from video in a single forward pass, making them practical autolabelers for unposed driving video. These pose estimation models, however, are trained and evaluated on clean, instrumented capture from calibrated rigs on a handful of fleets in limited geographies, whereas in-the-wild video comes from consumer dashcams that span millions of vehicles, diverse optics, challenging weather and lighting, and rare safety-critical events.

This leaves a gap between the labeled set and the in-the-wild distribution that grows with the diversity of the video, and how well pose estimation models generalize across it is largely unknown. Because accurate labels come only from instrumented capture, existing pose estimation models such as VGGT-$\Omega$~\cite{wang2026vggtomega} are least reliable on precisely the long-tail clips that make in-the-wild video valuable, and they fail there silently (\cref{fig:blindspot}): those videos lack ground truth, and existing benchmarks share the instrumented distribution of the training data, so benchmark accuracy reveals little about how they generalize. Nor can ground truth simply be collected for the tail, since instrumenting a vehicle returns the capture to the narrow distribution, and crashes, unknown optics, and uncontrolled conditions cannot be recorded on demand. Measuring a pose estimation model's generalization where it matters therefore requires a score computed from the video alone.

Closing this gap requires a pose estimation model that generalizes by learning from the in-the-wild distribution without labels, and a way to measure its accuracy on that distribution without ground truth. To address this gap, we present \textbf{Dash3R}, a recipe for building and evaluating pose estimation models that generalize to in-the-wild driving video, comprising a model and training procedure, a label-free evaluation metric, and a benchmark (\cref{fig:overview}).

For learning, the \textbf{Dash3R model} is a feed-forward metric odometry model that brings 24M unlabeled dashcam clips into training through \emph{latent-action world modeling} (\cref{fig:overview}c): a world model predicts frozen next-frame features from a latent action read from the pose tokens, so unlabeled target video shapes the pose representation itself. For evaluation, we introduce \emph{track reprojection error} (TRE), which triangulates independently tracked static points under the predicted poses and measures their multi-frame reprojection consistency~\cite{chen2023ore,rockwell2025dynpose,huang2025vipe} (\cref{fig:overview}d). Around TRE we build \textbf{Dash3R-Bench} (\cref{fig:overview}d) with two splits: on 1{,}000 instrumented-fleet scenes with RTK/INS ground truth; on 1{,}000 online dashcam videos, where ground truth cannot exist, TRE is the measurement. We release the benchmark in full, so that future pose estimation models can be scored on the same scenes, tracks, and protocol.

On Dash3R-Bench, the Dash3R model reduces Sim(3)-aligned trajectory error $6.9\times$ relative to the strongest baseline on held-out fleet driving, with metric scale error below $2\%$, and achieves the lowest TRE on the GT and dashcam splits~\cite{moura2025nexar}. Our contributions are:
\begin{itemize}
    \item \textbf{Dash3R}, a metric odometry model and training recipe that uses latent-action world modeling on unlabeled video to align a supervised pose representation with the in-the-wild target distribution.
    \item \textbf{Dash3R-Bench}, a public benchmark for ego-motion beyond instrumented capture that pairs 1{,}000 held-out fleet segments with RTK/INS ground truth and 1{,}000 online dashcam segments scored by the label-free TRE, which we validate against ground truth and analyze for what it can and cannot certify.
\end{itemize}

\section{Related Work}
\label{sec:related_works}

\paragraph{Feed-forward geometry and odometry.}
Feed-forward geometry models have rapidly displaced optimization for many reconstruction tasks. DUSt3R~\cite{wang2024dust3r} regresses pointmaps from image pairs, VGGT~\cite{wang2025vggt} and its successor VGGT-$\Omega$~\cite{wang2026vggtomega} predict cameras and geometry jointly from many views, Depth Anything~3~\cite{lin2025da3} adds metric depth, and Rig3R~\cite{li2025rig3r} conditions on camera rigs for driving. Optimization-based systems such as DROID-SLAM~\cite{teed2021droid} and MegaSaM~\cite{li2025megasam} remain strong at recovering camera motion from casual video, and OpenVO~\cite{nguyen2026openvo} targets ego-motion from uncalibrated dashcam footage through temporal and geometric priors. All of these methods are trained or tuned on curated, largely calibrated data. The Dash3R model adopts the VGGT architecture but addresses a different question: how to learn from the target distribution of in-the-wild dashcams when no labels exist for it.

\paragraph{Learning from unlabeled video.}
Self-supervision has long offered a route to motion without labels, from photometric view synthesis for depth and ego-motion~\cite{zhou2017unsupervised} to latent-action models, which infer a compact action between frames by requiring it to explain the next one~\cite{schmidt2024lapo,bruce2024genie}. LA-Pose pretrains such latent actions and then fine-tunes a pose decoder on a small labeled set~\cite{wang2026lapose}, while self-supervised video models such as V-JEPA learn general representations by predicting in feature space~\cite{assran2025vjepa2,murlabadia2026vjepa21}. Dash3R employs latent-action world modeling for a different purpose, namely to align a supervised model with an unlabeled target distribution, in the spirit of self-supervised adaptation to distribution shift~\cite{sun2020ttt}. Because its latent actions are read from the pose tokens and its world model predicts frozen DINOv3 features~\cite{simeoni2025dinov3}, the target video can shape the pose representation and nothing else.

\paragraph{Evaluating odometry.}
Odometry benchmarks rely on ground-truth trajectories from instrumented capture, which covers only a small part of the distribution of in-the-wild video. Several works therefore assess camera poses without ground truth. ORE~\cite{chen2023ore} reprojects static objects from lightweight tracklet annotations, DynPose-100K~\cite{rockwell2025dynpose} measures the Sampson error of human-annotated correspondences under the predicted poses, and ViPE~\cite{huang2025vipe} combines the Sampson error of automatic matches between consecutive frames with the disagreement between trajectories estimated from a video and from its reversal; related ground-truth-free criteria have also been used to tune SfM and SLAM systems~\cite{fontan2024gtf}. Such scores are inherently partial, because a trajectory can explain the images consistently and still be wrong, most obviously in metric scale. TRE follows the same principle in an automatic, multi-frame form, using long point tracks~\cite{doersch2024bootstap} triangulated across many frames, giving it stronger observability over pair-frame Sampson error. In Dash3R-Bench we validate against ground truth and TRE wherever both can be computed and rely on TRE alone where, as in the long tail, ground truth cannot be obtained.

\section{Dash3R}
\label{sec:method}

\begin{figure*}[t]
    \centering
    \includegraphics[width=\textwidth]{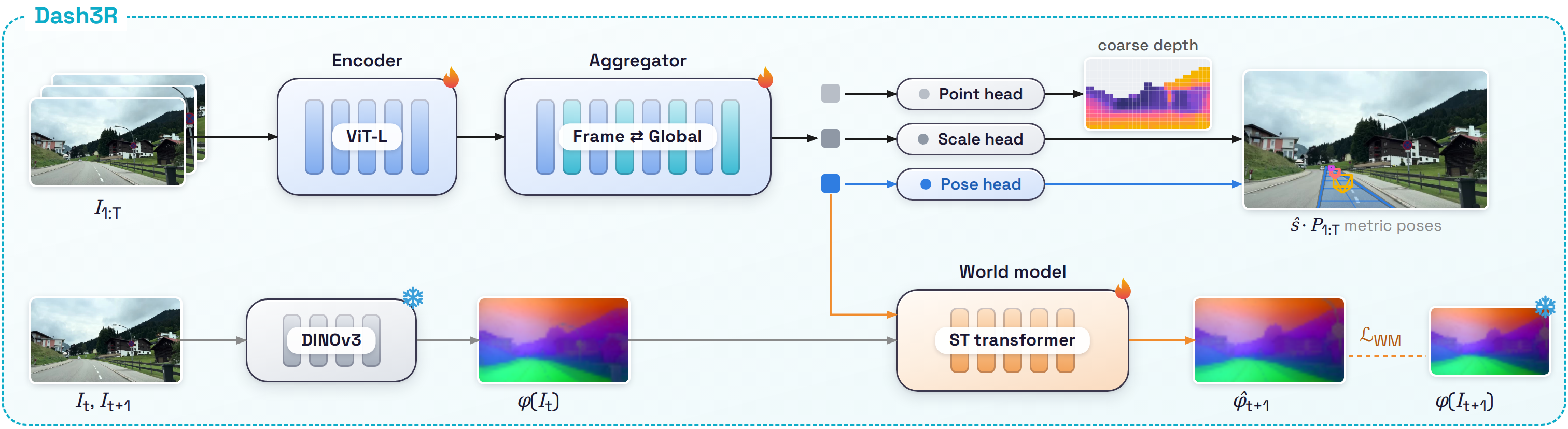}
    \caption{\textbf{The Dash3R model: feed-forward pose and scale, shaped by a latent-action world model.} A ViT-L encoder and an aggregator of alternating frame and global attention map a 16-frame clip to per-frame pose tokens $\mathbf{c}_t$, a scale token $\mathbf{c}_s$, and patch tokens, which the pose, scale, and point heads decode. During training, the world model (bottom) compresses each pose token into a latent action $\mathbf{z}_t$ and uses it to predict frozen DINOv3~\cite{simeoni2025dinov3} features of the next frame. Because its input and target are frozen, $\mathcal{L}_{\text{WM}}$ reaches the model only through $\mathbf{z}_t$, shaping the representation that the pose head decodes. Only the encoder, aggregator, and pose and scale heads are used at inference.}
    \label{fig:training_recipe}
\end{figure*}

The Dash3R model is a feed-forward model for metric ego-motion from dashcam video (\cref{fig:training_recipe}). We describe its architecture (\cref{sec:method_arch}), its objectives (\cref{sec:method_training}), and three ways in which training bridges clean but narrow labeled driving data and diverse but unlabeled dashcam video (\cref{sec:method_gap}).

\subsection{Model}
\label{sec:method_arch}

\paragraph{Backbone.}
The model takes $T=16$ frames $\{I_t\}_{t=0}^{T-1}$ from a single forward-facing camera, spaced 0.1--0.4\,s apart (\cref{sec:suppl_data}) and resized per batch to a random aspect ratio between 3:4 and 2:1 at a constant patch count, matching the crops of online video. Following VGGT~\cite{wang2025vggt}, a ViT-L/16 encoder produces patch tokens, to which we append a pose token per frame and clip-level scale tokens, and 24 alternating frame-wise and global attention blocks aggregate them across the clip. To better reason over dashcam videos, we initialize the encoder and aggregator from the video model V-JEPA~2.1~\cite{murlabadia2026vjepa21} rather than from an image or geometry model.

\paragraph{Relative pose with decoupled scale.}
The pose head follows the iterative VGGT camera head with AdaLN conditioning~\cite{peebles2023dit} and predicts, for each pair of consecutive frames, a relative rotation $\hat{\mathbf{R}}_t$ (axis-angle), a \emph{scale-normalized} translation $\hat{\bar{\mathbf{t}}}_t$, and the field of view, since dashcam intrinsics are typically unknown. Ground-truth steps are normalized by the mean step length, $\bar{\mathbf{t}}_t = \mathbf{t}_t/s$ with $s = \frac{1}{T-1}\sum_{t=1}^{T-1}\|\mathbf{t}_t\|$, and a small MLP on $\mathbf{c}_s$ predicts $\hat{s}$. Chaining the metric steps $\hat{s}\,\hat{\bar{\mathbf{t}}}_t$ keeps scale errors out of the direction of motion and isolates scale, which no label-free score observes (\cref{sec:reproj_safeguards}). A lightweight point head regresses the mean depth of each $16\times16$ patch from the patch tokens; it only regularizes the representation and is shared by metric and non-metric sources.

\paragraph{Latent-action world model.}
A bottleneck MLP $g$ maps each pose token, concatenated with the scale token, to a normalized latent action $\mathbf{z}_t = g([\mathbf{c}_t;\mathbf{c}_s]) \in \mathbb{R}^{50}$, and an 8-layer space-time transformer $F$, conditioned on $\mathbf{z}_{t+1}$ through AdaLN, predicts frozen DINOv3-S/16~\cite{simeoni2025dinov3} features $\phi(I_{t+1})$ from $\phi(I_t)$. As in latent-action models~\cite{schmidt2024lapo,bruce2024genie}, the bottleneck forces $\mathbf{z}_t$ to summarize how the view changes, which in a largely static scene is dominated by ego-motion; unlike them, the action is read from the tokens that the pose head decodes rather than from a separate inverse-dynamics network. Because $F$ reads and predicts frozen features, its loss reaches the model only through $\mathbf{z}_t$, so on unlabeled clips it shapes exactly the tokens that are decoded into metric pose on labeled ones. The world model is discarded after training.

\subsection{Training Objectives}
\label{sec:method_training}

We supervise all frame pairs $i<j$ to penalize drift, composing pairwise rotations $\hat{\mathbf{R}}_{ij}$ from the predicted steps and pairwise translations $\hat{\bar{\mathbf{t}}}_{ij}$ from the predicted steps under ground-truth rotations, so that rotation errors stay out of the translation loss:
\begin{equation}
    \mathcal{L}_{\text{pose}} = \sum_{k=1}^{K} \gamma^{K-k} \sum_{i<j} \ell^{(k)}_{ij} + \tfrac{1}{2}\mathcal{L}_{\text{FoV}},
\end{equation}
where $\ell^{(k)}_{ij} = \|\hat{\bar{\mathbf{t}}}^{(k)}_{ij} - \bar{\mathbf{t}}_{ij}\|_1 + d_{\angle}(\hat{\mathbf{R}}^{(k)}_{ij}, \mathbf{R}_{ij})$ adds the geodesic rotation angle $d_\angle$, $k$ indexes the $K$ refinement iterations of the pose head, and $\gamma=0.6$. The scale loss $\mathcal{L}_{\text{scale}} = \big(\log(1+\hat{s}) - \log(1+s)\big)^2$ and the per-patch depth loss $\mathcal{L}_{\text{depth}}$ apply only to sources with metric scale or depth (\cref{tab:suppl_sources}). The world model minimizes the cosine distance $d_{\cos} = 1-\cos$ between predicted and target features,
\begin{equation}
    \mathcal{L}_{\text{WM}} = \sum_{t=0}^{T-2} \sum_{p} m_p\, d_{\cos}\big(\hat{\phi}_{p,t+1},\, \phi_p(\tilde{I}_{t+1})\big),
\end{equation}
plus a smooth-$L_1$ term weighted by 0.1, where $\hat{\phi}_{t+1} = F(\phi(I_t), \mathbf{z}_{t+1})$, $m_p$ masks patches hidden by occlusion augmentation, and $\tilde{I}_{t+1}$ is the frame before appearance augmentation, so the world model never predicts an augmentation. The total loss $\mathcal{L} = \mathcal{L}_{\text{pose}} + \mathcal{L}_{\text{scale}} + \mathcal{L}_{\text{depth}} + \mathcal{L}_{\text{WM}}$ uses unit weights, and $\mathcal{L}_{\text{WM}}$, which applies to every clip, is the only loss on unlabeled dashcam video.

\subsection{Closing the Dashcam Gap}
\label{sec:method_gap}

Labeled training rests on 57.7M clips from an instrumented fleet, with poses from offline sensor-fusion odometry and, on part of the fleet, lidar, complemented by public driving datasets~\cite{sun2020waymo,alibeigi2023zod,burnett2023boreas,nvidia2025physicalaiav,mapillary2021metropolis}. Consumer dashcams instead span hundreds of camera models, countries, weather and lighting conditions, and abrupt maneuvers. We hypothesize that three complementary changes bridge this gap and test each in \cref{sec:results_ablations}.

\paragraph{1. Bringing labeled inputs toward dashcams.}
Every labeled clip receives a dashcam-style augmentation held fixed across the clip (\cref{fig:augmentation} in the supplementary material): a random camera rotation of up to $10^\circ$ per axis on calibrated sources, with the labels rotated accordingly and followed by a centered crop and zoom, together with windshield reflections, vignetting, blur, lens flare, sensor noise, fog, and occlusions. Real dashcam clips are never augmented.

\paragraph{2. Bringing dashcam video into the representation.}
24.0M unlabeled dashcam clips, whose estimated odometry is too unreliable for supervision, contribute only $\mathcal{L}_{\text{WM}}$. They are disjoint from Dash3R-Bench, and all ranked results are non-transductive; \cref{sec:results_main} separately applies the same loss to the benchmark videos.

\paragraph{3. Widening the pose distribution with synthetic data.}
Driving logs cover a narrow band of camera motion: mostly forward translation with gentle yaw and almost no pitch or roll. Supervising the pose head on far broader motion should make it robust to the abrupt maneuvers, unusual mounting angles, and camera shake of dashcam video. We therefore add synthetic sources with exact poses and depth: drone flight from Mid-Air~\cite{fonder2019midair}, free six-degree-of-freedom camera trajectories from TartanAir~v2~\cite{wang2020tartanair}, ground-robot traversals from TartanGround~\cite{patel2025tartanground}, and synthetic driving from ParallelDomain-4D~\cite{vanhoorick2024gcd} and Virtual KITTI~2~\cite{cabon2020vkitti2}, together about 13\% of samples (\cref{tab:suppl_sources}).

\section{Dash3R-Bench}
\label{sec:dash3r_bench}

\begin{table*}[t]
    \centering
    \caption{\textbf{Full-clip odometry.} KITTI~\cite{geiger2012kitti} uses 116 non-overlapping 20\,s clips at 5\,Hz; NVIDIA AV uses approximately 20\,s clips; Dash3R-Bench GT uses 30\,s clips.
    S-ATE (Sim(3)-aligned ATE) and RTE are in meters, RPE is the one-step rotation RMSE in degrees, and path-scale error in \%.
    Dash3R-Bench GT uses all 1{,}000 scenes in the current release. One configuration supplies all metrics for a method/dataset.
    Lower is better; \best{blue}/\second{orange} mark the best/second-best full-coverage results.
    $^\dagger$Up to scale; RTE and scale omitted. $^K$Original Rig3R and OpenVO-Heavy declare real KITTI training.
    TRE methodology: \cref{sec:suppl_eval}. Protocol: \cref{sec:results_setup}.}
    \label{tab:main_results}
    \small
    \label{tab:main_fullclip_results}
    \setlength{\tabcolsep}{4pt}
    \resizebox{\textwidth}{!}{%
    \begin{tabular}{@{}l cccc cccc cccc@{}}
        \toprule
        & \multicolumn{4}{c}{\textbf{KITTI}} & \multicolumn{4}{c}{\textbf{NVIDIA AV}} & \multicolumn{4}{c}{\textbf{Dash3R-Bench GT}} \\
        \cmidrule(lr){2-5} \cmidrule(lr){6-9} \cmidrule(l){10-13}
        \textbf{Method} & S-ATE & RPE ($^\circ$) & RTE & Scale & S-ATE & RPE ($^\circ$) & RTE & Scale & S-ATE & RPE ($^\circ$) & RTE & Scale \\
        \midrule
        \multicolumn{13}{@{}l}{\textit{Optimization-based}} \\
        MegaSaM~\cite{li2025megasam} & 1.857 & 0.222 & 0.710 & 28.704 & 28.986 & 1.028 & 4.244 & 59.450 & 32.694 & 2.051 & 3.686 & 41.600 \\
        ViPE~\cite{huang2025vipe} & 2.010 & \best{0.069} & 0.562 & 24.115 & 9.554 & \second{0.330} & 1.578 & 44.531 & 17.059 & \second{0.526} & 3.191 & 43.811 \\
        \multicolumn{13}{@{}l}{\textit{Feed-forward}} \\
        Rig3R$^\dagger$~\cite{li2025rig3r}$^K$ & 4.419 & 1.164 & n/a & n/a & 12.304 & 0.679 & n/a & n/a & 13.433 & 1.094 & n/a & n/a \\
        VGGT-$\Omega$$^\dagger$~\cite{wang2026vggtomega} & 1.896 & 0.192 & n/a & n/a & \second{5.224} & 0.469 & n/a & n/a & 10.087 & 1.058 & n/a & n/a \\
        Depth Anything 3~\cite{lin2025da3} & 1.717 & 0.224 & 0.328 & 12.680 & 9.493 & 0.503 & 1.151 & \second{16.371} & 13.211 & 1.135 & 1.969 & 17.442 \\
        OpenVO~\cite{nguyen2026openvo}$^K$ & \second{1.272} & 0.221 & \best{0.220} & \second{11.216} & 7.288 & 0.494 & \second{1.043} & 20.606 & 12.037 & 0.939 & 2.133 & \second{17.011} \\
        LA-Pose~\cite{wang2026lapose} & 3.499 & 0.821 & 2.022 & 103.385 & 5.261 & 0.623 & 1.158 & 44.510 & \second{6.648} & 0.870 & \second{1.650} & 34.464 \\
        \midrule
        \textbf{Dash3R} & \best{1.171} & \second{0.189} & \second{0.243} & \best{8.987} & \best{0.568} & \best{0.206} & \best{0.209} & \best{1.802} & \best{0.957} & \best{0.224} & \best{0.233} & \best{1.708} \\
        \bottomrule
    \end{tabular}}
\end{table*}

\begin{figure*}[t]
    \centering
    \includegraphics[width=\textwidth]{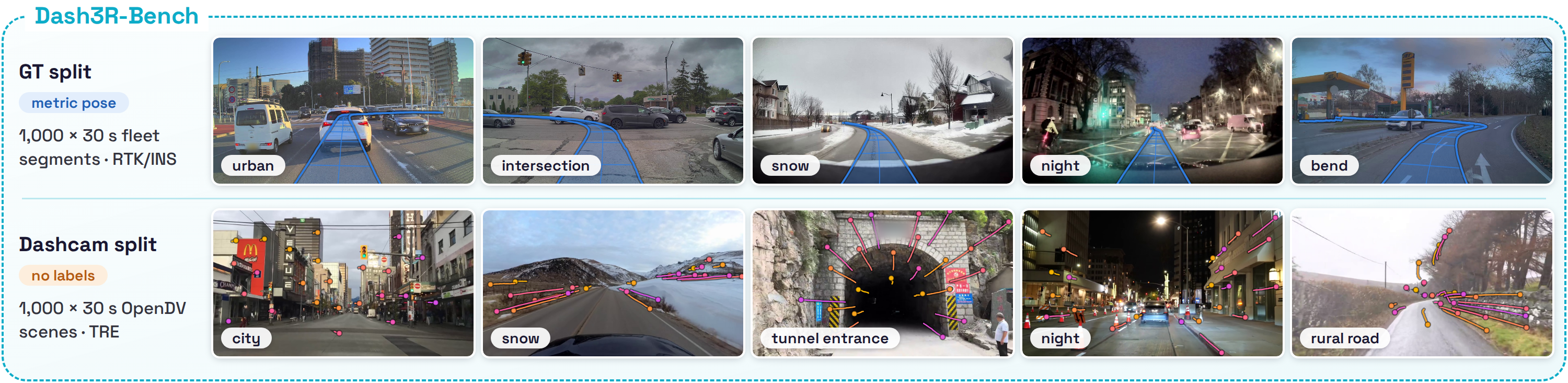}
    \caption{\textbf{Dash3R-Bench: a GT split for metric pose and an unlabeled dashcam split for TRE.} \emph{Top:} the GT split pairs instrumented-fleet segments with metric RTK/INS trajectories; each frame shows the first 80\,m of its ground-truth path, projected onto the road surface with the calibrated camera. \emph{Bottom:} actual frames from the frozen Dash3R-Bench Dashcam cohort with a spatially sampled subset of its independently computed, static-filtered BootsTAPIR~\cite{doersch2024bootstap} tracks. Colored trails show up to 1.2\,s of visible history; dots mark observations at the displayed frame.}
    \label{fig:bench_overview}
\end{figure*}

To evaluate how well models generalize to in-the-wild driving, we release Dash3R-Bench, which consists of two complementary splits, each of 1{,}000 frozen 30\,s clips from a single forward-facing camera (\cref{fig:bench_overview}; \cref{tab:benchmark_overview}). The \emph{GT split} contains held-out fleet clips curated to be diverse and informative for pose estimation, sampled jointly over speed, acceleration, curvature, country, and time of day with the kinematic tails up-weighted. The \emph{dashcam split} contains clips from OpenDV-YouTube videos~\cite{yang2024genad}, curated to be diverse in speed and curvature. For the GT split, we provide high-quality RTK/INS poses for metric evaluation. The dashcam split has no ground truth; instead, we propose the track reprojection error (TRE) as a proxy metric and show that it correlates strongly with ground-truth error (\cref{fig:reprojection_correlation}). We release both splits with their metadata, GT trajectories and calibration, precomputed tracks, and evaluation code.

\subsection{Track Reprojection Error (TRE)}
\label{sec:reproj}

\begin{figure}[t]
    \centering
    \includegraphics[width=\columnwidth]{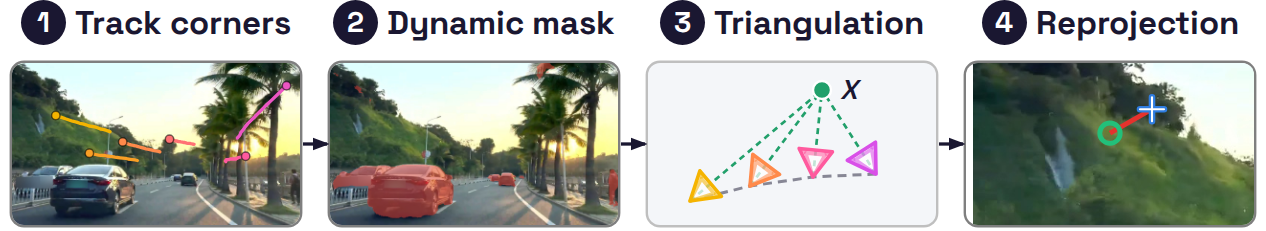}
    \caption{\textbf{Track reprojection error.} Corners are tracked through the clip, points on dynamic objects are discarded, and each remaining track is triangulated under a method's predicted poses and reprojected into every frame in which it is visible. Tracks and the dynamic mask (vehicles and pedestrians) are real Dash3R-Bench outputs for one frame; the triangulation and reprojection panels are schematic.}
    \label{fig:tre_pipeline}
\end{figure}

TRE follows prior label-free scores that measure how well predicted poses explain image correspondences~\cite{chen2023ore,rockwell2025dynpose,huang2025vipe}: if a predicted trajectory is correct, a static point tracked across many frames is consistent with a single 3D location seen from the predicted cameras. Unlike scores built on annotated correspondences~\cite{chen2023ore,rockwell2025dynpose}, TRE is fully automatic, and unlike epipolar errors between consecutive frames~\cite{huang2025vipe}, it triangulates each track across many frames, so drift over a window also raises the score.

\paragraph{Computation.}
We detect Shi--Tomasi corners~\cite{shi1994good} on static semantic classes such as road surface, buildings, and poles, and track them with BootsTAP~\cite{doersch2024bootstap} (\cref{fig:tre_pipeline}), yielding positions $\mathbf{u}_k^t$ for every track $k$ and frame $t$. Tracks are computed once, independently of every evaluated method, and form a core part of Dash3R-Bench. Given a method's camera-to-world poses $\hat{\mathbf{T}}_t$ and the stored camera model $(\mathbf{K},\mathbf{d})$, we triangulate each track into a point $\mathbf{X}_k$, refine it with the poses fixed, and reproject it into every frame in which it is visible, normalizing by the image size:
\begin{equation}
    e_k^t = \big\| \pi_{\mathbf{K},\mathbf{d}}\big(\hat{\mathbf{T}}_t^{-1} \mathbf{X}_k\big) - \mathbf{u}_k^t \big\| \,\big/\, \tfrac{W+H}{2}.
\end{equation}
Residuals are capped at 0.3, which is also the penalty for a track without valid reprojections. Each track and chunk score discards values above the 90th percentile to suppress moving objects and tracker failures, and TRE is the mean over segments, reported with its coverage. Chunking, calibration, and solver details are given in \cref{sec:suppl_eval}.

\paragraph{Complementary splits.}
Neither split suffices on its own. TRE reaches the in-the-wild distribution but is a relative consistency measure, not an absolute error: it cannot observe metric scale, which is absorbed into the triangulated points, and it is poorly conditioned when the camera barely translates. The GT split measures absolute metric error but misses the diversity of in-the-wild video. Together, ground truth certifies metric accuracy and validates TRE, while TRE extends evaluation to where ground truth cannot exist, so Dash3R-Bench provides a holistic evaluation.

\section{Experiments}
\label{sec:results}

\subsection{Setup}
\label{sec:results_setup}

\begin{table}[t]
    \centering
    \caption{\textbf{Track reprojection error (TRE) on Dash3R-Bench.} Mean residual in \% of $(W+H)/2$ (lower is better); best in \best{blue}, second in \second{orange}. The GT trajectory reference is not ranked. Bottom: offline adaptation, where the Dash3R recipe's world-model loss is additionally applied to the unlabeled benchmark videos.}
    \label{tab:tre_results}
    \small
    \setlength{\tabcolsep}{6pt}
    \begin{tabular}{@{}l cc@{}}
        \toprule
        & \multicolumn{2}{c}{\textbf{Dash3R-Bench}} \\
        \cmidrule(l){2-3}
        \textbf{Method}                 & GT             & Dashcam        \\
        \midrule
        GT trajectory reference         & 1.441          & --             \\
        \midrule
        MegaSaM~\cite{li2025megasam}                         & 7.248          & 3.564           \\
        ViPE~\cite{huang2025vipe}                            & 2.675          & \second{1.371} \\
        Rig3R~\cite{li2025rig3r}                           & 2.850          & 2.384           \\
        VGGT-$\Omega$~\cite{wang2026vggtomega}                   & 2.524          & 1.449           \\
        Depth Anything 3~\cite{lin2025da3}                & 2.097          & 1.597           \\
        OpenVO~\cite{nguyen2026openvo}                          & 3.373          & 3.649           \\
        LA-Pose~\cite{wang2026lapose}                         & \second{1.998} & 2.983           \\
        Dash3R                          & \best{1.455}   & \best{1.146}   \\
        \midrule
        \multicolumn{3}{@{}l}{\textit{Offline adaptation on target videos}} \\
        Dash3R + target-video WM        & 1.437          & 1.142          \\
        \bottomrule
    \end{tabular}
\end{table}
\begin{figure}[t]
    \centering
    \includegraphics[width=\columnwidth]{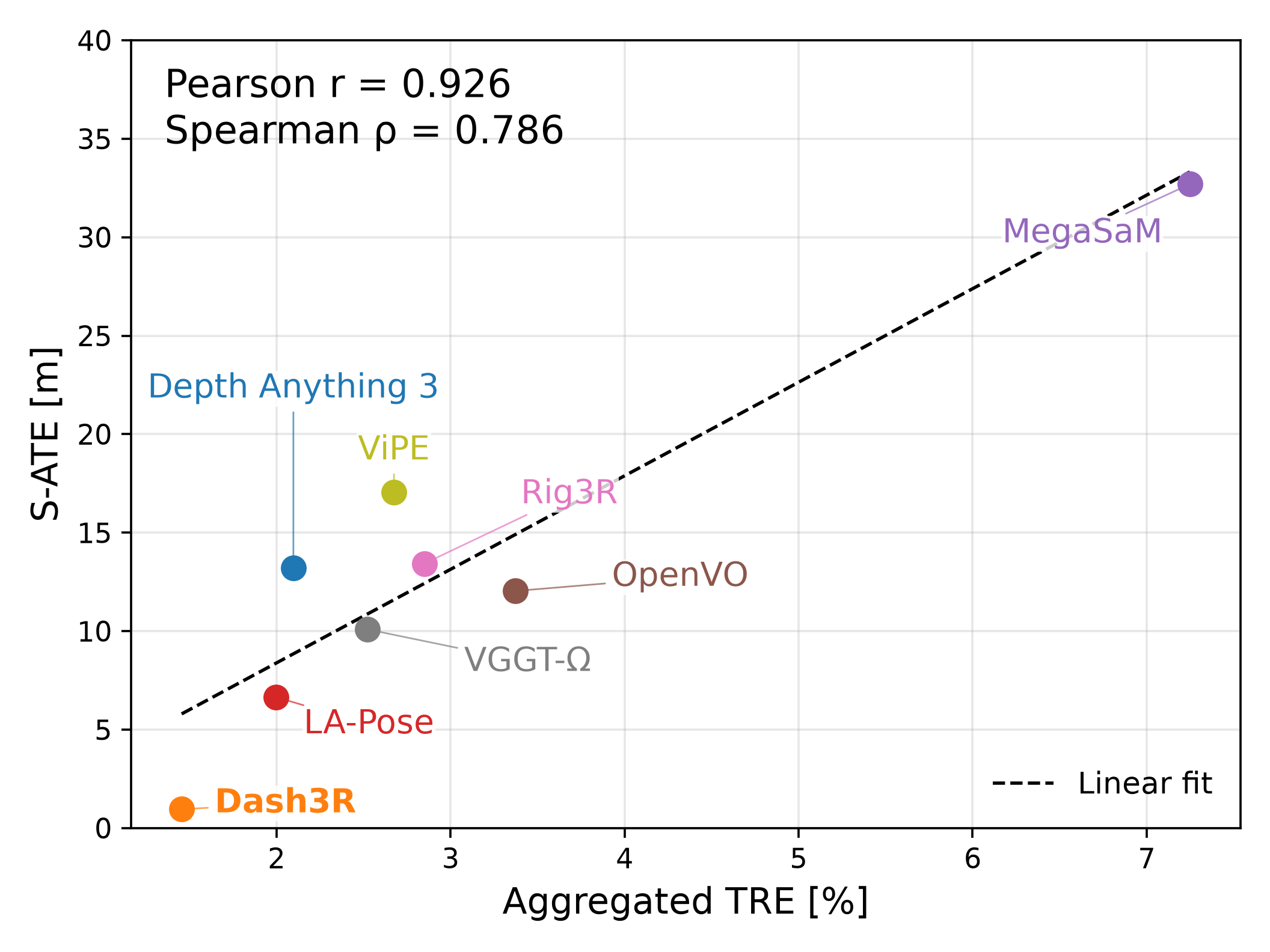}
    \caption{\textbf{TRE versus S-ATE on Dash3R-Bench GT.} Eight methods, each evaluated on all 1{,}000 released scenes using its selected complete configuration; dashed: linear fit. Values and statistics use the published aggregates in \cref{tab:main_results,tab:tre_results}.}
    \label{fig:reprojection_correlation}
\end{figure}

\begin{table*}[t]
    \centering
    \begin{minipage}[t]{0.49\textwidth}
        \centering
        {\small\textbf{(a) Closing the gap}}\\[2pt]
        \resizebox{\linewidth}{!}{%
        \begin{tabular}{@{}l ccc c@{}}
            \toprule
            \multicolumn{1}{c}{} & \multicolumn{3}{c}{\textbf{GT}} & \textbf{Dashcam} \\
            \cmidrule(r){1-1} \cmidrule(lr){2-4} \cmidrule(l){5-5}
            Variant & S-ATE & RPE ($^\circ$) & RTE & TRE \\
            \midrule
            Baseline supervision & \best{2.236} & \second{0.455} & \best{0.326} & 1.917 \\
            + dashcam augmentations & 2.436 & 0.464 & \second{0.352} & \second{1.790} \\
            + world modeling (Dash3R) & \second{2.239} & \best{0.396} & 0.372 & \best{1.699} \\
            \bottomrule
        \end{tabular}}
    \end{minipage}
    \hfill
    \begin{minipage}[t]{0.49\textwidth}
        \centering
        {\small\textbf{(b) Heads}}\\[2pt]
        \resizebox{\linewidth}{!}{%
        \begin{tabular}{@{}cccc ccc c@{}}
            \toprule
            \multicolumn{4}{c}{} & \multicolumn{3}{c}{\textbf{GT}} & \textbf{Dashcam} \\
            \cmidrule(r){1-4} \cmidrule(lr){5-7} \cmidrule(l){8-8}
            Pose & Point & WM-RGB & WM-DINO & S-ATE & RPE ($^\circ$) & RTE & TRE \\
            \midrule
            \checkmark &  &  &  & 2.413 & 0.458 & 0.388 & 1.769 \\
            \checkmark & \checkmark &  &  & 2.436 & 0.464 & \second{0.352} & 1.790 \\
            \checkmark & \checkmark & \checkmark &  & \second{2.372} & \second{0.439} & \best{0.342} & \second{1.766} \\
            \checkmark & \checkmark &  & \checkmark & \best{2.239} & \best{0.396} & 0.372 & \best{1.699} \\
            \bottomrule
        \end{tabular}}
    \end{minipage}
    \\[6pt]
    \begin{minipage}[t]{0.49\textwidth}
        \centering
        {\small\textbf{(c) Training data}}\\[2pt]
        \resizebox{\linewidth}{!}{%
        \begin{tabular}{@{}ccc ccc c@{}}
            \toprule
            \multicolumn{3}{c}{} & \multicolumn{3}{c}{\textbf{GT}} & \textbf{Dashcam} \\
            \cmidrule(r){1-3} \cmidrule(lr){4-6} \cmidrule(l){7-7}
            Fleet & Dashcam & Synthetic & S-ATE & RPE ($^\circ$) & RTE & TRE \\
            \midrule
            \checkmark &  &  & \second{2.096} & 0.425 & 0.383 & 1.857 \\
            \checkmark & \checkmark &  & 2.208 & 0.443 & \second{0.350} & 1.800 \\
            \checkmark &  & \checkmark & \best{2.092} & \best{0.390} & \best{0.344} & \second{1.720} \\
            \midrule
            \checkmark & \checkmark & \checkmark & 2.239 & \second{0.396} & 0.372 & \best{1.699} \\
            \bottomrule
        \end{tabular}}
    \end{minipage}
    \hfill
    \begin{minipage}[t]{0.49\textwidth}
        \centering
        {\small\textbf{(d) Initialization}}\\[2pt]
        \resizebox{\linewidth}{!}{%
        \begin{tabular}{@{}l ccc c@{}}
            \toprule
            \multicolumn{1}{c}{} & \multicolumn{3}{c}{\textbf{GT}} & \textbf{Dashcam} \\
            \cmidrule(r){1-1} \cmidrule(lr){2-4} \cmidrule(l){5-5}
            Initialization & S-ATE & RPE ($^\circ$) & RTE & TRE \\
            \midrule
            DINOv2~\cite{oquab2023dinov2} & 5.288 & 0.935 & 0.699 & 2.708 \\
            DINOv3~\cite{simeoni2025dinov3} & 4.436 & 0.840 & 0.622 & 2.276 \\
            VideoMAE~\cite{tong2022videomae} & \second{3.738} & \second{0.707} & \second{0.588} & \second{2.015} \\
            V-JEPA 2.1~\cite{murlabadia2026vjepa21} (Dash3R) & \best{2.239} & \best{0.396} & \best{0.372} & \best{1.699} \\
            \bottomrule
        \end{tabular}}
    \end{minipage}
    \caption{\textbf{Ablations.} GT and Dashcam denote the two Dash3R-Bench splits. Final 75k checkpoints varying (a)~dashcam-gap mechanisms, (b)~heads, (c)~training data, and (d)~initialization. S-ATE and RTE in meters, RPE in degrees, TRE in \%; lower is better.}
    \label{tab:ablations}
\end{table*}

\begin{figure*}[t]
    \centering
    \includegraphics[width=\textwidth]{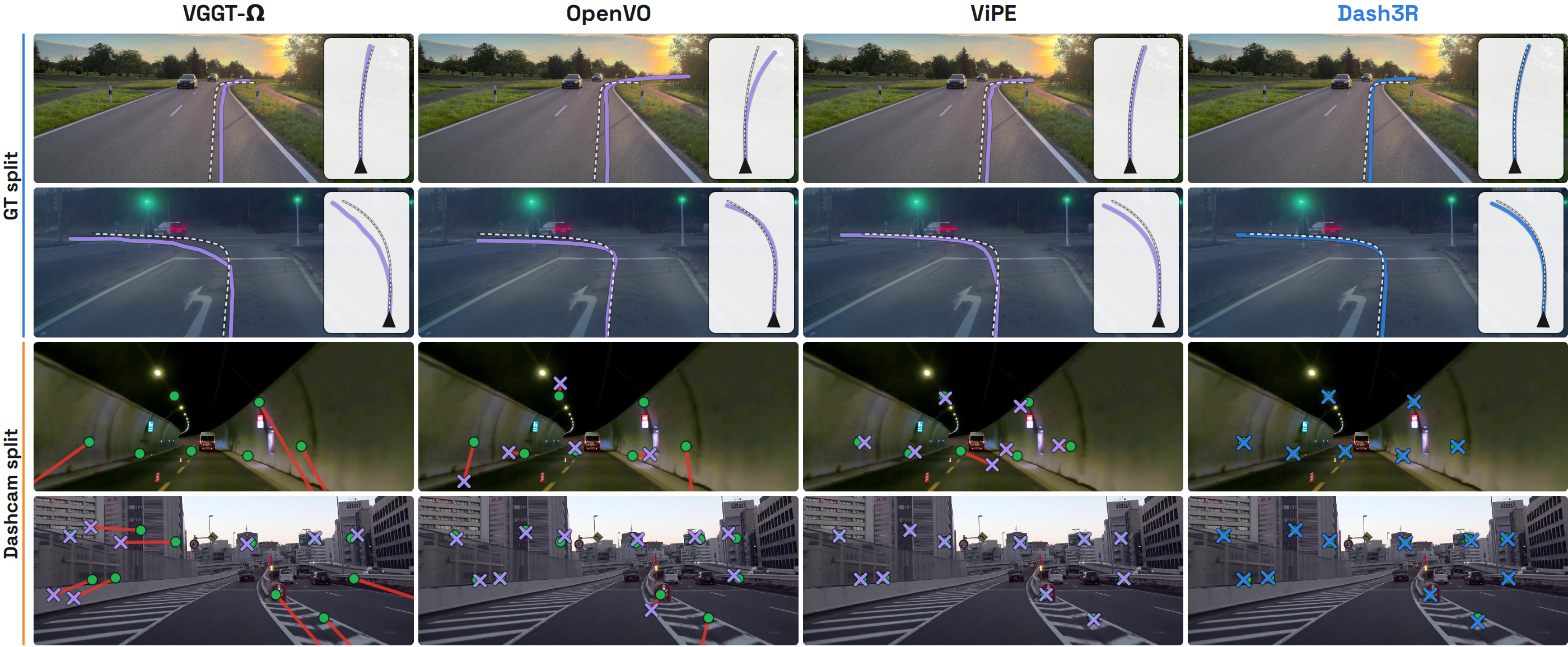}
    \caption{\textbf{Qualitative results on Dash3R-Bench, one column per method.} \emph{GT split:} the next 5\,s of predicted motion against RTK/INS ground truth (white dashes), with a true-scale top view; baselines are scaled to the ground-truth path length, the Dash3R model is not. \emph{Dashcam split} (Dash3R-Bench Dashcam, no GT): each red line joins an observed track point (green dot) to its reprojection under the method's poses (\(\times\)). Frames are cropped to their lower 70\%; selected examples.}
    \label{fig:qualitative}
\end{figure*}

\paragraph{Implementation.}
We train the Dash3R model for 220k steps on 128 H100 GPUs with one 16-frame clip per GPU, using AdamW~\cite{loshchilov2019adamw} with a learning rate of $10^{-4}$ and cosine decay. It has about 1.3B parameters, 1.1B of which are used at inference (details in \cref{sec:suppl_training}).

\paragraph{Protocol.}
We evaluate metric pose on KITTI Odometry~\cite{geiger2012kitti} (116 clips of 20\,s), NVIDIA AV (200 test clips), and the 1{,}000 Dash3R-Bench GT scenes, and TRE additionally on Dash3R-Bench Dashcam. We report Sim(3)-aligned ATE (S-ATE)~\cite{umeyama1991least,sturm2012benchmark}, one-step translation (RTE) and rotation (RPE, in degrees) errors, and median path-scale error. NVIDIA AV and Dash3R-Bench GT are in distribution: NVIDIA AV contributes clips from its training split, and Dash3R-Bench GT consists of held-out runs from the training fleet. KITTI is out of distribution, as no real KITTI data is used in training (only its synthetic counterpart, Virtual KITTI~2~\cite{cabon2020vkitti2}), so it measures zero-shot transfer.

\paragraph{Baselines.}
We compare against optimization-based odometry (MegaSaM~\cite{li2025megasam} and ViPE~\cite{huang2025vipe}), feed-forward geometry models (Rig3R~\cite{li2025rig3r}, VGGT-$\Omega$~\cite{wang2026vggtomega}, and Depth Anything~3~\cite{lin2025da3}), and learned visual odometry (OpenVO~\cite{nguyen2026openvo} and LA-Pose~\cite{wang2026lapose}). Rig3R and VGGT-$\Omega$ predict trajectories up to scale, so we report only their scale-free metrics.

\subsection{Main Results}
\label{sec:results_main}

\paragraph{Metric odometry.}
Among the methods in \cref{tab:main_results}, the Dash3R model has the lowest S-ATE, metric RTE, rotation RPE and scale error on NVIDIA AV and Dash3R-Bench GT. Its S-ATE is 0.568\,m and 0.957\,m, respectively 9.2$\times$ and 6.9$\times$ lower than the strongest baseline on each set, and its scale error stays below 2\%. ViPE\textquotesingle s competitive rotations do not imply accurate metric translation: its median path-scale error is 30--45\%. Example trajectories appear in \cref{fig:qualitative} (top rows).

\paragraph{Zero-shot transfer to KITTI.}
KITTI is out of distribution for the Dash3R model, so these results are zero-shot, unlike those of Rig3R and OpenVO, which report training on real KITTI. The Dash3R model still has the lowest S-ATE (1.171\,m) among the methods in \cref{tab:main_results}, while ViPE has the lowest RPE (0.069$^\circ$) and OpenVO the lowest RTE (0.220\,m, versus 0.243\,m). Its path-scale error rises to 8.99\%, so zero-shot transfer does not preserve its sub-2\% in-distribution scale accuracy.

\paragraph{Track reprojection error.}
On all 1{,}000 Dash3R-Bench GT scenes, the Dash3R model has the lowest TRE (1.455\%), followed by LA-Pose (1.998\%), against 1.441\% for the GT-trajectory reference (\cref{tab:tre_results}). On Dash3R-Bench Dashcam, the Dash3R model again has the lowest TRE (1.146\%), followed by ViPE (1.371\%). The Dash3R model also achieves the lowest TRE on 100 real crash and near-collision dashcam clips from Nexar~\cite{moura2025nexar} (\cref{sec:suppl_long_tail}). Reprojected tracks appear in \cref{fig:qualitative} (bottom rows).

\paragraph{Offline adaptation.}
Because $\mathcal{L}_{\text{WM}}$ requires no labels, the Dash3R recipe extends to any unlabeled corpus available offline: continuing to train the Dash3R model with the world-model loss on that corpus adapts its pose representation to it. Applied to the Dash3R-Bench videos, this further lowers TRE from 1.455\% to 1.437\% on the GT split and from 1.146\% to 1.142\% on the dashcam split, at no labeling cost (\cref{tab:tre_results}, bottom).

\paragraph{Validating TRE against ground truth.}
On the identical 1{,}000 GT scenes, aggregate TRE correlates strongly with S-ATE across all eight methods (Pearson $r=0.926$, Spearman $\rho=0.786$; \cref{fig:reprojection_correlation}). Methods that score better on TRE have lower ground-truth trajectory error, so TRE can be trusted as a proxy for pose accuracy where ground truth is unavailable, which is precisely the setting of the dashcam split.

\subsection{Ablations}
\label{sec:results_ablations}

Each study in \cref{tab:ablations} changes one factor of the final recipe and trains for 75k steps on 32 GPUs. Dash3R-Bench GT measures in-distribution accuracy and Dash3R-Bench Dashcam measures generalization to the target distribution; as Dash3R targets the latter, a dashcam gain at a small in-distribution cost indicates less reliance on the labeled distribution, not a weaker model.

\paragraph{Closing the gap.}
Dashcam augmentation lowers Dash3R-Bench Dashcam TRE from 1.917\% to 1.790\% at the cost of in-distribution S-ATE (2.236 to 2.436\,m), as the model no longer fits only clean fleet video (\cref{tab:ablations}a). World modeling lowers TRE further to 1.699\% and gives the lowest RPE while returning S-ATE to the baseline (2.239\,m). These results support the first two proposed mechanisms.

\paragraph{Heads.}
The point head lowers RTE from 0.388 to 0.352\,m, leaving S-ATE and TRE close. This supports the use of point regularization for metric scale signal (\cref{tab:ablations}b). Among world-model targets, RGB gives the lowest RTE, whereas DINOv3~\cite{simeoni2025dinov3} features give the lowest S-ATE, RPE, and TRE.

\paragraph{Training data.}
Fleet data alone gives the second-lowest S-ATE (2.096\,m) but the highest dashcam TRE (1.857\%), the profile of a model fit to the labeled distribution (\cref{tab:ablations}c). Adding unlabeled dashcam video or synthetic data lowers TRE, synthetic data more so (1.720\% against 1.800\%), and the full mixture gives the lowest TRE (1.699\%), while S-ATE stays within 0.15\,m across all mixtures. This is strong support for our hypothesis 3.

\paragraph{Initialization.}
V-JEPA~2.1~\cite{murlabadia2026vjepa21} gives the lowest errors on every metric (\cref{tab:ablations}d). VideoMAE~\cite{tong2022videomae}, DINOv3, and DINOv2~\cite{oquab2023dinov2} reach 3.74, 4.44, and 5.29\,m S-ATE.

\section{Conclusion}
\label{sec:conclusion}

Pose estimation models are trained and benchmarked on clean, instrumented capture, yet fail silently on the in-the-wild video they are meant to label. The Dash3R model addresses this by world modeling on 24M unlabeled dashcam clips through its own pose tokens, together with dashcam-style augmentation and synthetic pose diversity, and lowers trajectory error $6.9\times$ on held-out fleet driving while attaining the lowest TRE on dashcam video and real crashes. By releasing Dash3R-Bench, we hope methods will be judged by how they generalize to the video that needs labels.

\paragraph{Limitations.}
The Dash3R model sees short single-camera clips, so long trajectories are chained, and TRE cannot certify metric scale.

\section*{LLM Usage Statement}
We used Claude (Anthropic), a large language model, as a writing and coding assistant.
For the paper, it helped draft and edit text in all sections and prepare the LaTeX for tables and figures.
For the research code, it assisted with implementing and running training, evaluation, and data-processing pipelines.
The authors directed this work, checked all code, results, and text, and take full responsibility for the content of the paper.

{
    \small
    \bibliographystyle{ieeenat_fullname}
    \bibliography{main}
}

\clearpage
\maketitlesupplementary
\appendix

\section{Training Data}
\label{sec:suppl_data}

\cref{tab:suppl_sources} lists every training source. All sources are reduced to a single forward-facing camera, undistorted, and sampled as 16-frame clips. Fleet and dashcam sources use four fixed frame spacings of 0.1, 0.2, 0.3, and 0.4\,s, so that a clip spans 1.5--6\,s. Each public source instead draws a base spacing per clip from a range suited to its frame rate and motion, 0.1--0.4\,s for most sources, 0.2--0.8\,s for TartanAir~v2~\cite{wang2020tartanair}, and 0.08--0.3\,s for Mid-Air~\cite{fonder2019midair}, and perturbs individual spacings by up to 0.05\,s; because these sources provide a pose for every frame, the labels remain exact.

\begin{table}[t]
    \centering
    \caption{\textbf{Training sources.} Ground truth and nominal share of training samples for each source.}
    \label{tab:suppl_sources}
    \small
    \setlength{\tabcolsep}{4pt}
    \resizebox{\columnwidth}{!}{%
    \begin{tabular}{@{}lllr@{}}
        \toprule
        \textbf{Source} & \textbf{Type} & \textbf{Ground truth} & \textbf{Share (\%)} \\
        \midrule
        \multicolumn{4}{l}{\emph{Fleet with lidar}} \\
        Instrumented fleet, with lidar & real & lidar + pose & 29.52 \\
        NVIDIA AV~\cite{nvidia2025physicalaiav} & real & lidar + pose & 4.32 \\
        Boreas~\cite{burnett2023boreas} & real & lidar + pose & 2.88 \\
        ZOD~\cite{alibeigi2023zod} & real & lidar + pose & 2.88 \\
        Waymo Open~\cite{sun2020waymo} & real & lidar + pose & 2.88 \\
        \midrule
        \multicolumn{4}{l}{\emph{Posed driving}} \\
        Instrumented fleet & real & pose & 18.48 \\
        Posed dashcam & real & pose + calibration & 4.00 \\
        Mapillary Metropolis~\cite{mapillary2021metropolis} & real & MVS depth + pose & 2.88 \\
        \midrule
        \multicolumn{4}{l}{\emph{Dashcam}} \\
        Unlabeled dashcam & real & none (world model only) & 19.20 \\
        \midrule
        \multicolumn{4}{l}{\emph{Synthetic}} \\
        ParallelDomain-4D~\cite{vanhoorick2024gcd} & synthetic & depth + pose & 5.76 \\
        TartanAir v2~\cite{wang2020tartanair} & synthetic & depth + pose & 2.16 \\
        Mid-Air~\cite{fonder2019midair} & synthetic & depth + pose & 2.16 \\
        TartanGround~\cite{patel2025tartanground} & synthetic & depth + pose & 1.44 \\
        Virtual KITTI 2~\cite{cabon2020vkitti2} & synthetic & depth + pose & 1.44 \\
        \bottomrule
    \end{tabular}}
\end{table}
\begin{table}[t]
    \centering
    \caption{\textbf{Composition of Dash3R-Bench.} The full GT set contains 1{,}000 clips, all with complete RTK/INS coverage for metric pose and TRE. The dashcam split contains 1{,}000 OpenDV-YouTube~\cite{yang2024genad} clips scored by TRE. Both splits are released with frozen manifests, precomputed tracks, and evaluation code.}
    \label{tab:benchmark_overview}
    \small
    \setlength{\tabcolsep}{3pt}
    \begin{tabular}{@{}llrll@{}}
        \toprule
        \textbf{Split} & \textbf{Source} & \textbf{Size} & \textbf{Length} & \textbf{Pose Labels} \\
        \midrule
        GT & instrumented fleet & 1{,}000 & 30\,s & RTK/INS \\
        Dashcam & OpenDV-YouTube & 1{,}000 & 30\,s & none \\
        \bottomrule
    \end{tabular}
\end{table}

\section{Augmentation}
\label{sec:suppl_aug}

\begin{figure}[t]
    \centering
    \includegraphics[width=\columnwidth]{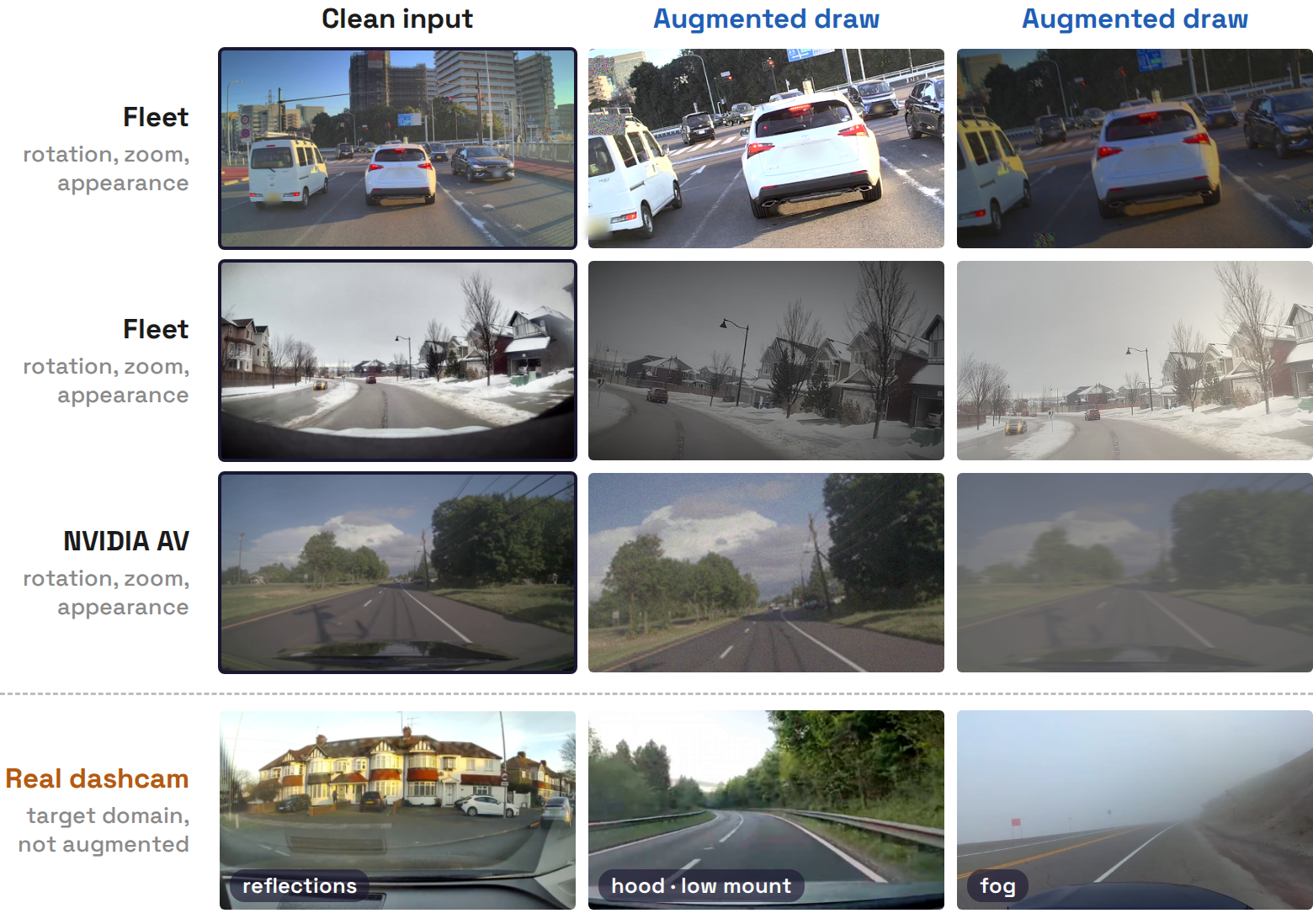}
    \caption{\textbf{Dashcam-style augmentation of labeled clips.} Each row shows a labeled clip and two random draws of camera rotation, zoom, and appearance changes. Real dashcam clips (bottom) already exhibit such effects and are not augmented.}
    \label{fig:augmentation}
\end{figure}

\paragraph{Geometry.}
\Cref{fig:augmentation} shows example draws. On calibrated sources, we apply a random 3D camera rotation of up to $10^\circ$ per axis and take the largest centered, aspect-preserving crop. Depth sources and the pre-projected Waymo~\cite{sun2020waymo} lidar receive the zoom but no rotation.

\paragraph{Appearance.}
For each clip, we apply color jitter ($p{=}0.7$), windshield reflections (0.4), vignetting (0.4), block occlusions with a fill fixed per clip (0.35), Gaussian or motion blur (0.25 each, mutually exclusive), sharpening (0.2), lens flare (0.2), sensor noise (0.2), and fog (0.15).

\begingroup
\setlength{\dbltextfloatsep}{12pt plus 2pt minus 2pt}
\begin{figure*}[!t]
    \begin{minipage}[c]{0.65\textwidth}
        \includegraphics[width=\linewidth]{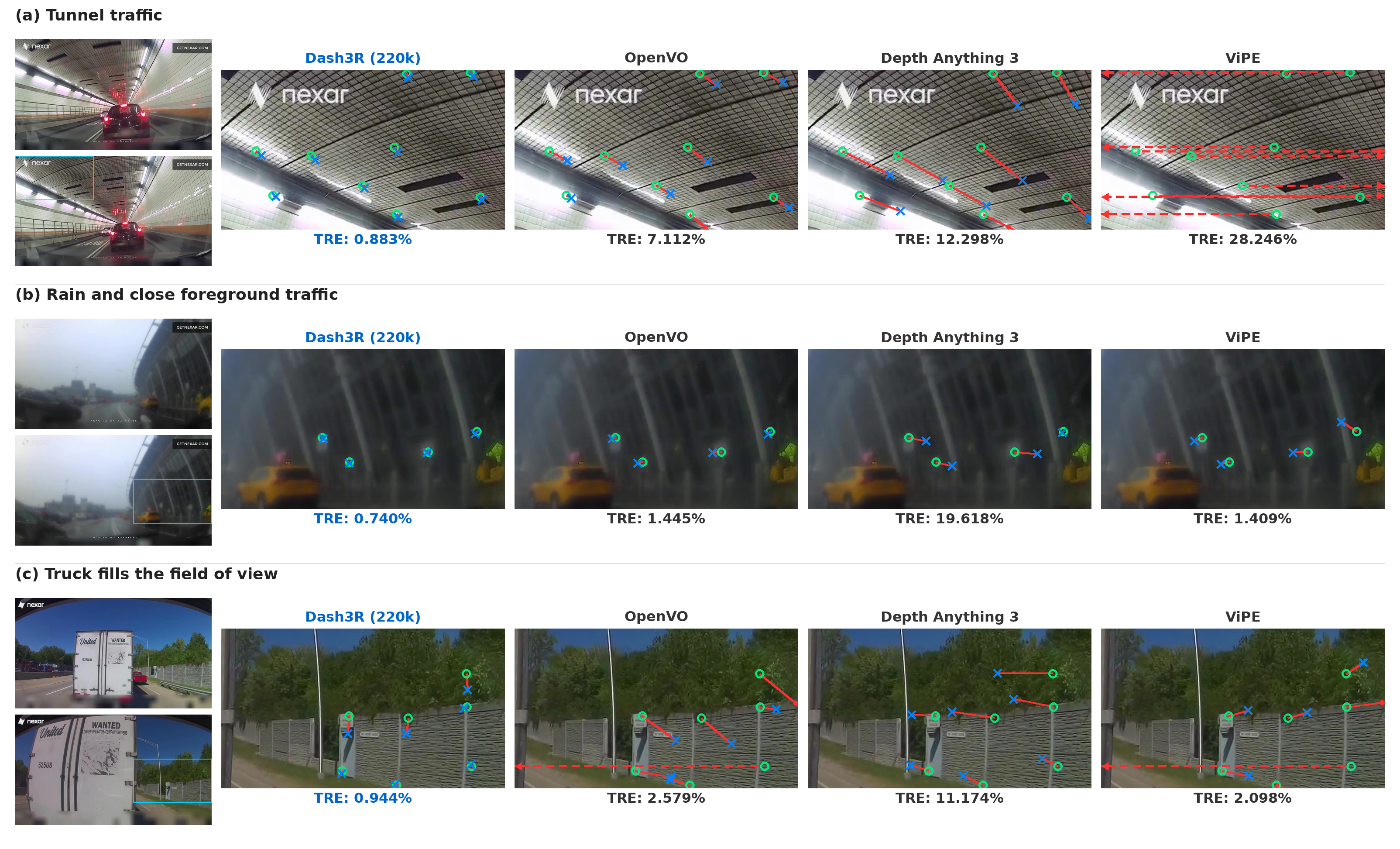}
    \end{minipage}\hfill
    \begin{minipage}[c]{0.32\textwidth}
        \captionsetup{skip=0pt,justification=raggedright}
        \caption{\textbf{Reprojection errors by method on long-tail Nexar~\cite{moura2025nexar} incidents.} Green circles: observed static points; blue crosses: reprojections; solid red lines: error. Dashed red arrows mark invalid projections; their lengths and directions are schematic. Cyan boxes locate identical background crops. Labels report full-clip TRE for selected success cases (no GT poses). The Dash3R model uses the final 220k checkpoint.}
        \label{fig:nexar_reprojection}
    \end{minipage}
\end{figure*}

\section{Training Details}
\label{sec:suppl_training}

\paragraph{Model.}
The image encoder is a ViT-L/16 with register tokens. The encoder is initialized with V-JEPA~2.1~\cite{murlabadia2026vjepa21} weights which are copied into each of the 24 frame and 24 global attention blocks of the aggregator; the global blocks receive rotary temporal position encodings. The pose head predicts axis-angle rotations. The world model's action path is normalized by a parameter-free LayerNorm. The point head and the world model are trained from scratch. The model has about 1.3B parameters: roughly 0.9B in the backbone, 0.2B in the pose head, 0.16B in the world model, and roughly 3 million in the scale and point heads, so that about 1.1B are used at inference.

\paragraph{Optimization.}
AdamW~\cite{loshchilov2019adamw} with $\beta=(0.9, 0.95)$, weight decay 0.05, and gradient clipping at 1.0; learning rate $10^{-4}$ with 20k warm-up steps and cosine decay to $10^{-6}$, with the pretrained backbone at $0.1\times$ the head learning rate. One clip per GPU on 128 H100 GPUs for 220k steps, in bf16 mixed precision with losses in fp32.

\section{Evaluation Protocol}
\label{sec:suppl_eval}

\paragraph{Metric pose.}
KITTI Odometry~\cite{geiger2012kitti} uses 116 non-overlapping 20\,s clips sampled at 5\,Hz. NVIDIA AV test contributes 200 complete source clips of about 20\,s, also sampled at 5\,Hz. Dash3R-Bench GT and Dash3R-Bench Dashcam use 30\,s clips sampled every 0.4\,s. Pose, TRE, and their aggregate correlation use all 1{,}000 fully RTK-covered scenes in the current GT release. S-ATE fits one scale per complete trajectory using Umeyama alignment, RTE and RPE use adjacent sampled poses, and the scale error is $100\,\mathrm{median}_i|L_i^{\mathrm{pred}}/L_i^{\mathrm{GT}}-1|$ over clip path lengths $L_i$. Clips are weighted equally.

\paragraph{Baselines.}
We use released weights for all baselines where available. For VGGT-$\Omega$~\cite{wang2026vggtomega}, we use the authors' retrained reproduction checkpoint. For Depth Anything~3~\cite{lin2025da3}, we recover camera poses from the predicted ray maps, which the authors report generally improves pose accuracy. ViPE~\cite{huang2025vipe} uses its pose-only pipeline with the MoGe2~\cite{wang2025moge2} ViT-L depth prior and released dynamic masks. Rig3R and ViPE receive intrinsics transformed to their input grid, and ViPE holds them fixed; LA-Pose uses intrinsics for its training-matched reprojection, the Dash3R model only to center its input crop, and the other baselines estimate calibration from the images.

\paragraph{TRE.}
 Dash3R-Bench GT and Dash3R-Bench Dashcam use overlapping 128-frame chunks on their source clocks, and Nexar~\cite{moura2025nexar} two overlapping 256-frame chunks. Shi--Tomasi corners on static semantic classes are re-detected every 8 frames and tracked with BootsTAPIR~\cite{doersch2024bootstap}; tracks must be visible in at least 20 frames. Residuals are normalized by $(W+H)/2$ and capped at 0.3, which is also the penalty for a track without any valid reprojection. Tracks are optimized using GBA with Huber robustification. As part of the optimization a global focal length is refined, with a $10\%$ $\sigma$ prior. Other intrinsics and extrinsics (poses) are kept fixed.

\begin{figure*}[!t]
    \centering
    \includegraphics[width=\textwidth]{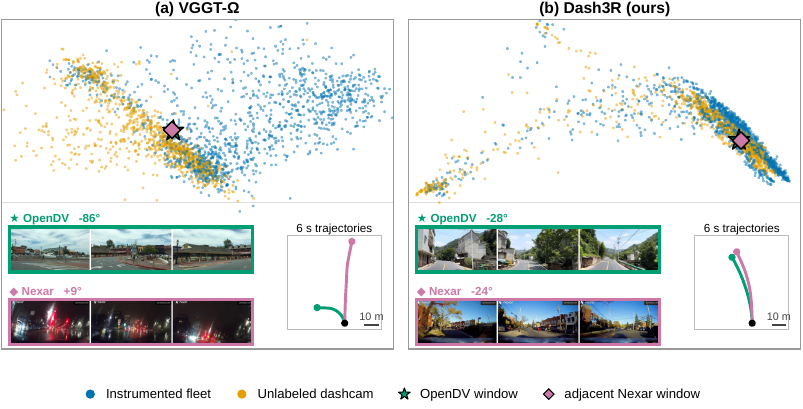}
    \captionsetup{skip=4pt}
    \caption{\textbf{Latent space of pose tokens.} PCA of per-window pose tokens (Dash3R) and camera tokens (VGGT-$\Omega$), fitted on instrumented-fleet and unlabeled-dashcam windows. VGGT-$\Omega$ places the two sources in separate clusters, whereas Dash3R places them on one manifold. In each panel, an OpenDV window ($\star$) and a Nexar window ($\Diamond$) that overlap in the plot are shown with their frames and 6\,s trajectories. For VGGT-$\Omega$, the overlapping windows follow different paths. For Dash3R, they follow the same path.}
    \label{fig:suppl_latent}
\end{figure*}

\section{TRE Failure Modes and Safeguards}
\label{sec:reproj_safeguards}

No label-free score can certify a trajectory by itself, since a trajectory can explain the images consistently and still be wrong; what matters is knowing which errors it detects and which it cannot. We test this directly on the GT split, where TRE's linear association and rank agreement with scale-aligned pose error differ substantially (\cref{fig:reprojection_correlation}); here we discuss the principal ways in which it could mislead.

\paragraph{Scale.}
In ideal projective geometry, a global rescaling of the trajectory can be absorbed into the triangulated points, so TRE cannot certify metric scale, which we evaluate on the GT split. Numerical scale invariance is not automatic. The Dash3R model's decoupled scale head makes the intended division explicit: reprojection assesses image consistency, while the GT split assesses scale.

\paragraph{Degenerate motion.}
Because points are triangulated from the predicted poses, TRE measures self-consistency rather than agreement with an external reference. Little camera translation leads to poorly conditioned triangulation. Public full-clip TRE excludes clips with less than 1\,m of GT camera travel, using the same fixed selection for every method. This leaves near-static track intervals inside moving clips, so the filter does not resolve every degeneracy. We report GT-trajectory reprojection as a reference for tracking and triangulation error.

\paragraph{Intrinsics and calibration.}
Every method is scored with the same static tracks and stored nominal calibration, and all methods follow the same dataset-specific calibration policy (\cref{sec:suppl_eval}), while inference retains each method\textquotesingle s own calibration protocol.

\section{Very Long-Tail Evaluation}
\label{sec:suppl_long_tail}

Nexar~\cite{moura2025nexar} contains real crashes and near-collisions, which are among the rarest and most safety-critical cases in the long tail of driving. We evaluate 100 incident-positive 15\,s clips from its training split, sampling inputs every 0.4\,s. Without GT poses or measured calibration, we use TRE to evaluate the pose estimation quality of various baselines in this setting. Every method completes all 100 clips, and the Dash3R model achieves the lowest TRE (\cref{tab:nexar_long_tail}).

\paragraph{Qualitative comparisons.}
\cref{fig:nexar_reprojection} shows selected cases where the Dash3R model explains independently tracked background points more consistently than OpenVO~\cite{nguyen2026openvo}, Depth Anything~3~\cite{lin2025da3}, and ViPE, despite tunnel lighting, rain, and close foreground traffic. The same visible tracks and background crop are used for every method, so the smaller reprojection residuals directly illustrate improved geometric consistency on these examples.

\subsection{Dash3R-Bench Dashcam}
\label{sec:suppl_dashcam}

Dash3R-Bench Dashcam contains 1{,}000 fixed 30-second clips from 994 OpenDV-YouTube~\cite{yang2024genad} training videos. These clips are curated to maximize visual and pose diversity, similar to the ground truth set, by using autolabelers and then performing joint-distribution sampling. Point tracks are computed once, in seven 128-frame chunks with 64-frame overlap on the 15\,Hz source clock, and are shared by all methods together with the RGB-inferred scoring calibration. Inputs are sampled every 0.4\,s. MegaSaM~\cite{li2025megasam} and ViPE run continuously; the other main-table methods use 16-frame windows with four-frame overlap. VGGT-$\Omega$~\cite{wang2026vggtomega} uses prediction-only dense-scale reconciliation; metric models and the remaining baselines retain rigid unit-scale stitching. Every method and variant covers all 1{,}000 clips, and each clip has equal weight.

\section{Latent Space Analysis}
\label{sec:suppl_latent}

Dash3R's world model provides a training signal on unlabeled dashcam video, which has no pose labels (\cref{tab:suppl_sources}).
Here we examine its effect on the learned representation, specifically the per-frame pose tokens from which the world model derives its latent actions (\cref{sec:method_arch}).

\paragraph{Setup.}
We split each video into 6\,s windows of 16 frames sampled every 0.4\,s and represent each window by its pose tokens averaged over frames.
As a baseline we use the camera tokens of VGGT-$\Omega$, which is trained with pose supervision only.
Both models receive identical input crops.

\paragraph{Feature space.}
\Cref{fig:suppl_latent} (top) projects the windows onto the first two principal components, computed from instrumented-fleet and unlabeled-dashcam windows.
For VGGT-$\Omega$, the two sources form noticeably separate clusters.
For Dash3R, they lie on a single manifold whose leading component follows vehicle speed, and public OpenDV-YouTube~\cite{yang2024genad} and Nexar~\cite{moura2025nexar} windows fall on the same manifold.

\paragraph{Retrieval.} 
If features are correlated with motion, the nearest neighbor of a window should follow a similar trajectory.
For each OpenDV window, we retrieve the most similar Nexar window by cosine similarity and count the retrieval as a match if the two trajectories, aligned at the start and normalized by path length, differ by less than 10\% of the path length.
Each model is evaluated with its own reconstructed trajectories.
Dash3R retrieves a matching trajectory for 65.7\% of the 1{,}305 moving queries, against 46.4\% for VGGT-$\Omega$. \Cref{tab:suppl_latent} reports other tolerances and the reverse direction.
\Cref{fig:suppl_latent} shows, for each model, an OpenDV window and a Nexar window that overlap in the plot. For VGGT-$\Omega$, one turns sharply left while the other drives straight. For Dash3R, both similarly curve left.

\paragraph{}
Both Nexar and OpenDV have never been seen during training for either model. However, the feature space of Dash3R is much more tightly shaped towards pose similarity, showing the generalization capabilities of the Dash3R training recipe for in-the-wild pose estimation.

\begin{table}[t]
    \centering
    \caption{\textbf{Very long-tail evaluation.} TRE (\%) on all 100 Nexar~\cite{moura2025nexar} incident clips, which every method completes. Lower is better; best and second-best in \best{blue} and \second{orange}.}
    \label{tab:nexar_long_tail}
    \small
    \setlength{\tabcolsep}{4pt}
    \begin{tabular}{@{}l c@{}}
        \toprule
        \textbf{Method} & \textbf{TRE (\%)} \\
        \midrule
        MegaSaM~\cite{li2025megasam} & 12.355 \\
        Rig3R~\cite{li2025rig3r} & 5.007 \\
        VGGT-$\Omega$~\cite{wang2026vggtomega} & \second{1.873} \\
        Depth Anything 3~\cite{lin2025da3} & 3.957 \\
        OpenVO~\cite{nguyen2026openvo} & 3.024 \\
        LA-Pose~\cite{wang2026lapose} & 3.122 \\
        ViPE~\cite{huang2025vipe} & 4.405 \\
        Dash3R & \best{1.379} \\
        \bottomrule
    \end{tabular}
\end{table}

\begin{table}[t]
    \centering
    \caption{\textbf{Cross-source retrieval in the latent space.} Share of retrievals (\%, $\uparrow$) whose trajectory matches the query within a tolerance $\tau$ of the path length. Each model is scored with its own reconstructed trajectories.}
    \label{tab:suppl_latent}
    \small
    \setlength{\tabcolsep}{3.5pt}
    \begin{tabular}{@{}lcccccc@{}}
        \toprule
        & \multicolumn{3}{c}{OpenDV $\rightarrow$ Nexar} & \multicolumn{3}{c}{Nexar $\rightarrow$ OpenDV} \\
        \cmidrule(lr){2-4} \cmidrule(l){5-7}
        Method & $\tau{=}5\%$ & $10\%$ & $15\%$ & $5\%$ & $10\%$ & $15\%$ \\
        \midrule
        VGGT-$\Omega$ & 24.9 & 46.4 & 59.3 & 14.7 & 44.9 & 56.4 \\
        Dash3R & \textbf{39.5} & \textbf{65.7} & \textbf{78.7} & \textbf{30.8} & \textbf{66.0} & \textbf{73.7} \\
        \bottomrule
    \end{tabular}
\end{table}

\endgroup
\section{Calibration under Camera Rotations}
\label{sec:suppl_calibration_rotation}

\begin{table*}[t]
    \centering
    \caption{\textbf{Calibration under synthetic camera rotations.} Equal-weight means over the first 100 Dash3R-Bench GT scenes, all successful for every method. Errors are in degrees. Lower is better; best and second-best in \best{blue} and \second{orange}. Vehicle-up is a proxy for GeoCalib's gravity target; consistency measures equivariance. GeoCalib does not estimate yaw.}
    \label{tab:calibration_rotation}
    \small
    \setlength{\tabcolsep}{4pt}
    \begin{tabular}{@{}ll cccc@{}}
        \toprule
        \textbf{Method} & \textbf{Input} & Up-tilt proxy & Consistency & Vertical FOV & Full SO(3) \\
        \midrule
        Dash3R + calibration head & 16 real frames & \best{0.983} & \best{0.526} & \best{0.932} & \best{1.146} \\
        Dash3R + calibration head & 1 image repeated 16 times & \second{1.146} & \second{0.744} & \second{1.102} & \second{1.847} \\
        GeoCalib~\cite{veicht2024geocalib} & 1 image & 2.481 & 0.833 & 11.502 & n/a \\
        \bottomrule
    \end{tabular}
\end{table*}

\begin{figure*}[!t]
        \includegraphics[width=\linewidth]{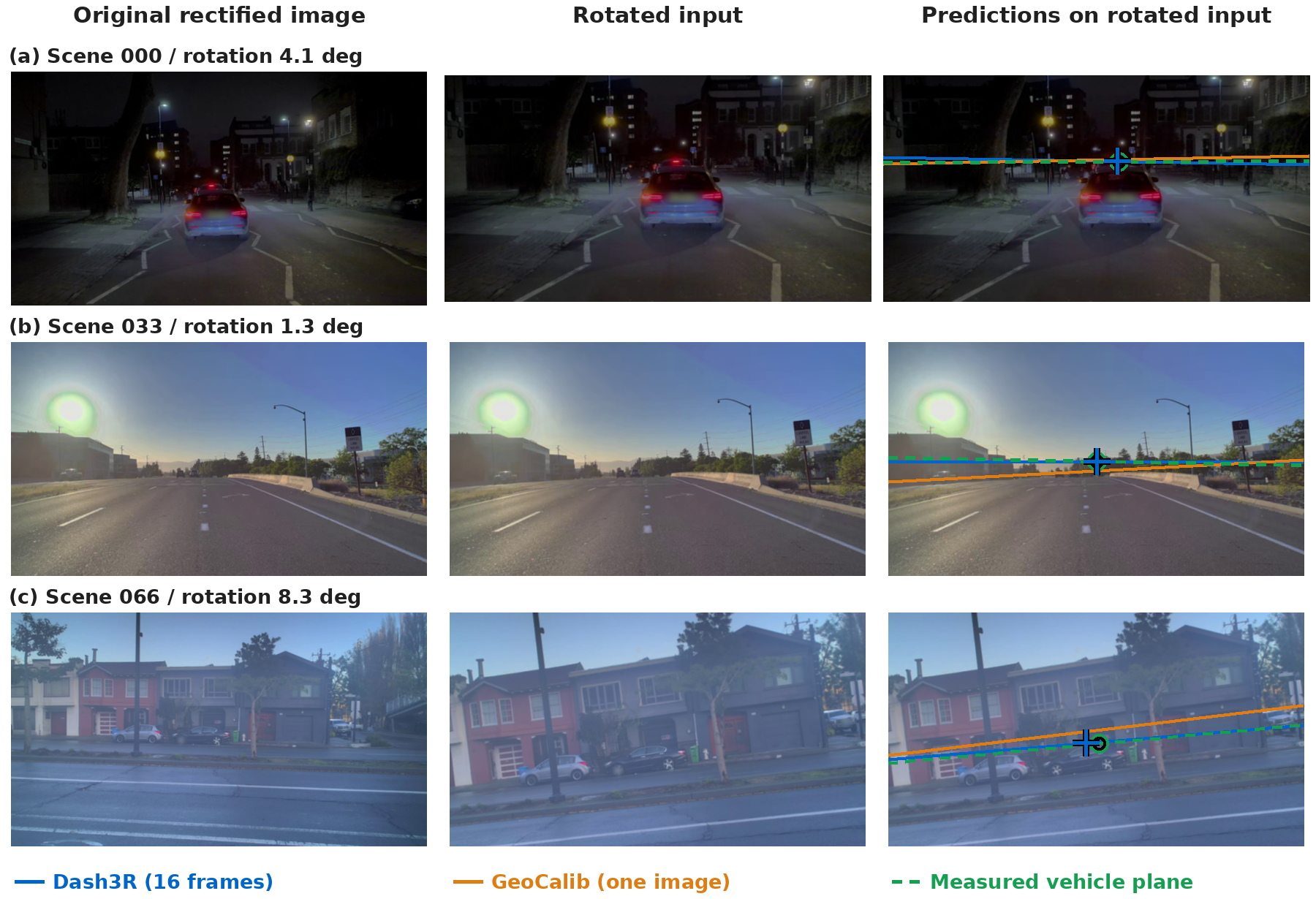}
        \captionsetup{skip=0pt,justification=raggedright}
        \caption{\textbf{Calibration predictions under synthetic camera rotations.} Scenes 000, 033, and 066 were fixed before scoring. Columns show the original rectified image, rotated input, and predictions on the rotated input. Blue: the Dash3R model using 16 real frames; orange: GeoCalib~\cite{veicht2024geocalib} using the displayed image; dashed green: measured vehicle-plane reference. Predicted lines use each method's intrinsics and up direction, $\ell=K^{-\top}\hat u$. The blue cross and green circle mark the predicted and measured vehicle-forward vanishing point. The reference is vehicle calibration, not world-gravity ground truth.}
        \label{fig:calibration_rotation}
\end{figure*}

Another key area in embodied AI related to pose estimation is camera extrinsics prediction. Being able to predict the motion of the camera, along with the relative pose of the camera with respect to the robot body, are key conditions for grounding the robot actions to its observations. On that front, we explore how Dash3R can be extended to camera extrinsics rotation prediction for in-the-wild driving scenes.

\paragraph{Frozen-backbone adaptation.}
We attach a focus-of-expansion, horizon, and field-of-view (FOV) head to the backbone of the final 220k-step Dash3R model and train only this head for 50k steps on calibrated fleet clips. The model is trained by applying random rotations to fleet images, and supervising on the corresponding transformed extrinsics. The Dash3R backbone is kept frozen to retain the generalization capabilities.

\paragraph{Diagnostic protocol.}
We use the first 100 scenes in the released Dash3R-Bench GT manifest, taking the first 16 front-facing frames at 0.4\,s spacing. We apply the training-matched calibrated 3D rotation sampler, bounded by $10^\circ$ per camera-axis Euler component, with a single transform shared across each clip and a centered crop that avoids invalid pixels. The realized total rotation ranges from $0.187^\circ$ to $10.902^\circ$, with mean $4.301^\circ$.

\paragraph{Inputs and baseline.}
The native Dash3R model uses all 16 rotated frames and is scored on the first frame. GeoCalib~\cite{veicht2024geocalib} uses that same first RGB image with its official pinhole weights and no focal or gravity priors. As an ablation, we repeat the first image 16 times with zero relative timestamps for the Dash3R model, adding no unique visual information. This satisfies the frozen backbone's temporal input requirement but is not native single-frame inference. GeoCalib's stochastic decoder uses a fixed scene-specific seed shared between the original and rotated inputs.

\paragraph{Metrics and interpretation.}
The measured vehicle-to-camera rotation defines a vehicle-up direction $u$, whereas GeoCalib estimates world gravity. We therefore call the angular error against $u$ a \emph{vehicle-up tilt proxy}; road grade and bank can contribute to GeoCalib's error. We also report paired rotation consistency,
\begin{equation}
    E_{\mathrm{cons}}=\angle\!\left(\hat u_{\mathrm{rot}},\,Q\hat u_{\mathrm{orig}}\right),
\end{equation}
where $Q$ is the known applied camera rotation. This removes the unknown vehicle/world-up offset from the target comparison, but measures equivariance rather than absolute calibration accuracy. Vertical FOV is scored against the transformed measured intrinsics. Full SO(3) error compares predicted and measured vehicle-to-camera rotations and is available only for the Dash3R model, since GeoCalib does not estimate yaw.

\paragraph{Results.}
All methods complete all 100 scenes (\cref{tab:calibration_rotation}); \cref{fig:calibration_rotation} shows the three examples fixed before scoring. The native Dash3R model reaches $1.146^\circ$ mean full-rotation error (median $1.055^\circ$, 90th percentile $1.893^\circ$), compared with $1.847^\circ$ for the repeated-image ablation. Its mean vehicle-frame roll, pitch, and yaw residuals are $0.907^\circ$, $0.222^\circ$, and $0.428^\circ$. It has lower mean tilt-proxy, consistency, and FOV errors than GeoCalib on this diagnostic.

\end{document}